# Multi-Class Fault Diagnosis of Hydraulic Rock Drills

Yun Lin

Foxconn Interconnect Technology

## Abstract

This report presents a fault diagnosis system for hydraulic rock drills, addressing the 11-class classification task on the PHM 2022 Conference Data Challenge. A gradient-boosted tree classifier using only the 30 most informative hand-crafted features achieves a mean leave-one-individual-out accuracy of **96.78% ± 1.50%**. To mitigate the domain shift between machines, we add two lightweight stages: a reference-based calibration that aligns each test machine's healthy baseline using the 20 healthy reference cycles provided by the benchmark, and two pair-specific MMD-regularized classifiers targeting the dominant F6/F7 and NF/F4 confusion pairs. These stages raise the accuracy to **99.02% ± 0.76%** and reduce errors associated with the four dominant misclassification directions by **82%.** With Optuna-tuned base hyper-parameters the full system reaches **99.17% ± 0.58%**. Beyond average accuracy, the proposed approach reduces cross-machine variability from 1.50 to 0.58 percentage points and improves the worst-performing machine from **94.28% to 99.03%**. These results demonstrate that compact feature engineering, lightweight distribution adaptation, and targeted specialist classifiers can provide accurate, stable, and interpretable cross-machine fault diagnosis without requiring a complex deep neural architecture.

## 1. Introduction

The PHM 2022 Data Challenge focuses on condition monitoring of hydraulic rock drills. The task is to classify each operating cycle into one of eleven states: one normal condition and ten induced fault conditions generated by removing or modifying components at different locations within the machine. Because the official fault-mode definitions are not disclosed, the diagnostic model must learn directly from the observed signals rather than rely on a predefined physics-based failure model.

A major difficulty is the substantial domain shift across machines. Individual machines differ in their baseline pressure levels, flow rates, and spectral characteristics, and these differences can be more pronounced than the fault-related variations of interest. Under a random sample-level split, cycles from the same machine may appear in both the training and test sets, allowing a classifier to exploit machine-specific signatures and produce an overly optimistic estimate of performance. The goal of this study is therefore to learn fault representations that transfer across machines and remain effective when applied to an unseen unit.

To this end, the diagnosis pipeline is built in four stages. First, each drilling cycle is partitioned into three fixed windows covering its beginning, center, and end, and each cycle is represented by 1,790 hand-crafted features spanning time-domain, spectral, wavelet, envelope, and cross-crop families (Sections 3.1–3.2). Second, model-based importance ranking retains the thirty features carrying the most reproducible fault information across machines in each fold (Section 3.4). Third, two MMD-regularized sub-models target the dominant F6/F7 and NF/F4 confusion pairs identified through error analysis (Sections 3.6 and 4). Finally, machine-specific distributional shift is mitigated through quantile mapping and reference-based calibration using the twenty healthy reference cycles provided for each machine (Sections 3.3 and 3.5). Together, these stages improve mean LOIO accuracy from 96.78% ± 1.50% to 99.02% ± 0.76% and reduce errors associated with the four dominant misclassification directions by 82.0%. With Optuna-tuned hyperparameters, the full system reaches 99.17% ± 0.58%.

# 2. Data

Data are provided by the 2022 PHM Conference Data Challenge on hydraulic rock drills. Hydraulic pressure signatures are sampled at 50 kHz at three locations (pin, pdmp, po) from a rock drill operating in a test cell, with ten induced fault modes plus a no-fault condition. Each recording is one impact cycle of 571–748 samples. The data are organized into *individuals* distinct machine and test-rig configurations which differ in ways that are irrelevant to the fault label but strongly visible in the signal.

**Table 1.** Available pressure sensor names and description.

| Sensor | Sampling | Description |
| --- | --- | --- |
| Pin | 50 kHz | Percussion pressure |
| Pdmp | 50 kHz | Damper pressure |
| Po | 50 kHz | Pressure behind the piston |

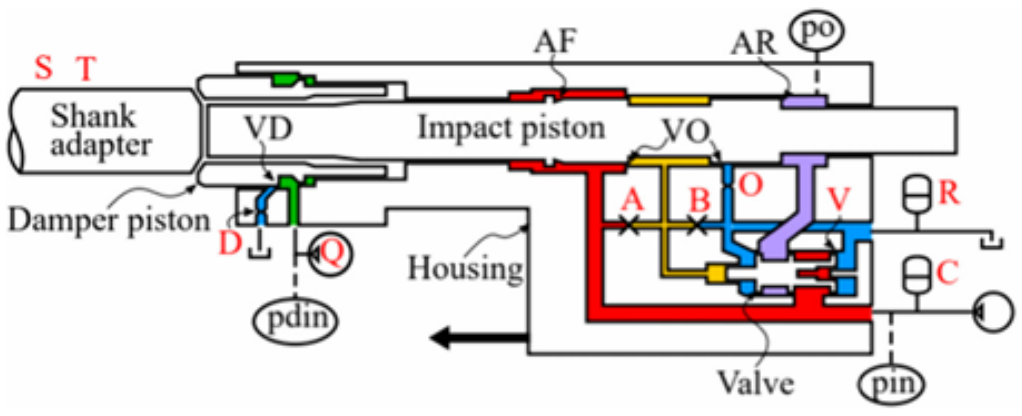

**Fig. 1** Rock drill precision and damping system.

## 2.1 Structure of Data Files

Each individual is distributed as seven CSV files, three for the labeled data and one for healthy references:

- data_pin{i}.csv, data_pdmp{i}.csv, data_po{i}.csv — one row per impact cycle for the three pressure channels. The first column is the class label (1 = no fault, 2–11 = the ten fault modes); the remaining columns are the pressure samples of that cycle. Because cycle length varies with operating condition (571–748 samples), rows are ragged and cannot be read by a standard tabular parser; a custom line-wise reader is used to load them into aligned arrays.

- ref_pin{i}.csv, ref_pdmp{i}.csv, ref_po{i}.csv — 20 additional healthy reference cycles recorded from the same individual under the no-fault condition. These references are unlabeled exemplars of normal behavior and are used in this work to build per-individual healthy templates for the DTW-distance features and for the per-fold quantile-mapping statistics.

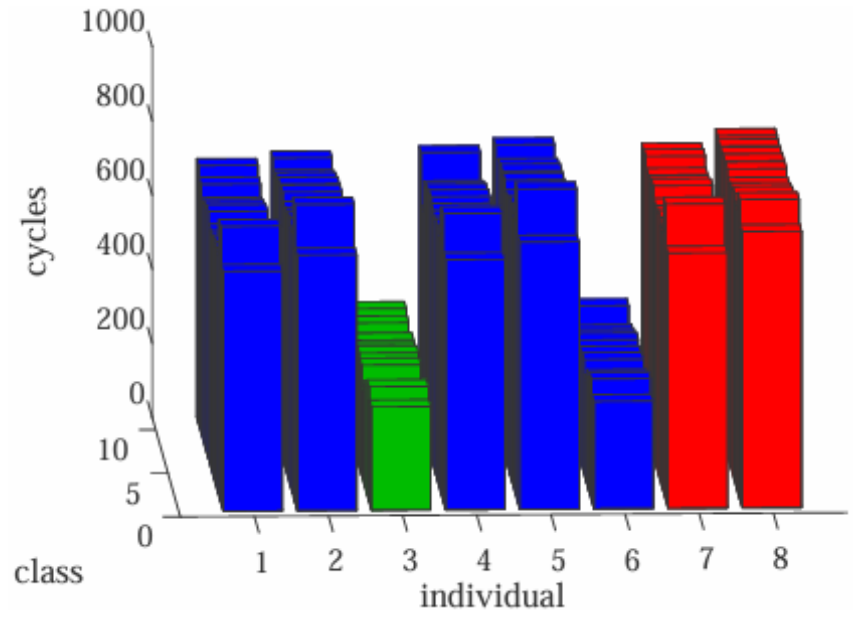

**Fig. 2** The number of labeled cycles per individual. Only the six training individuals (1, 2, 4, 5, 6) carry labels and enter training; individuals 7 and 8 are provided as validation, and individual 3 as the official test set, whose labels are withheld. *(Train blue, validation red, test green; individuals without labels are marked.)*

**Table 2.** Fault-class labels and descriptions. (PHM Society, 2022)

| Label | Letter | Description |
| --- | --- | --- |
| 1 | NF | No-fault |
| 2 | T | Thicker drill steel |
| 3 | A | A-seal missing. Leakage from high pressure channel to control channel. |
| 4 | B | B-seal missing. Leakage from control channel to return channel. |
| 5 | R | Return accumulator, damaged. |
| 6 | S | Longer drill steel. |
| 7 | D | Damper orifice is larger than usual. |
| 8 | Q | Low flow to the damper circuit. |
| 9 | V | Valve damage. A small wear-flat on one of the valve lands. |
| 10 | O | Orifice on control line outlet larger than usual. |
| 11 | C | Charge level in high pressure accumulator is low. |

# 3. Methodology

The proposed framework (Fig. 3) addresses machine-to-machine shift at three levels with three lightweight mechanisms: quantile mapping removes the marginal shift of individual features; reference calibration against the test machine's healthy cycles removes a residual, machine-wide location shift; and two gated pair-specific sub-models correct the decision boundaries of the two class pairs in which the remaining errors concentrate. Sections 3.1–3.2 describe data preprocessing and feature extraction; Sections 3.3–3.5 present quantile mapping, feature selection, and health-reference calibration; Section 3.6 introduces the pair-specific sub-models, and Section 3.7 defines the evaluation protocol.

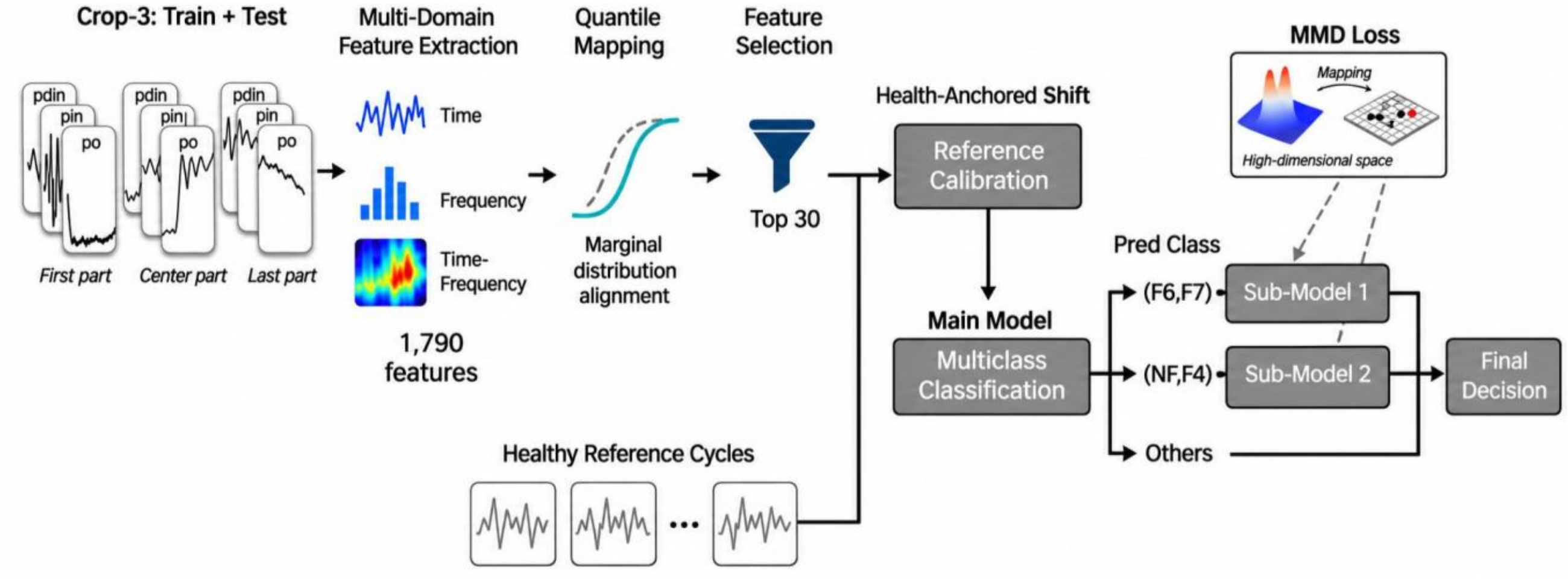

**Fig. 3** Overall architecture of the proposed fault diagnosis system. Features extracted from four training machines and one test machine are aligned by quantile mapping (marginal shift) and, after Top-30 selection, by reference calibration against the test machine's healthy cycles (health-anchored shift). A CatBoost baseline model is refined by two gated pair-specific sub-models: an MMD-regularized logistic classifier for windows predicted as (F6, F7), and (NF, F4). The Crop-3 preprocessing illustration on the left is adapted from Kim et al. [3] under the CC BY 3.0 US License.

## 3.1 Data Preprocessing

Each run of the rock drill is recorded as three synchronously sampled pressure channels — *pin*, *pdmp*, and *po*. Because cycles are of variable length and several fault signatures are localized within the drilling cycle rather than spread uniformly over it, each cycle is described by three fixed-length windows of 300 samples taken from its beginning, center, and end (first / center / last part), so that every cycle contributes three feature vectors and the within-cycle evolution of the signal is preserved. This design is motivated by the analysis of Kim et al. [3], who showed that the hardest fault pair on this dataset is separable only through statistics computed over short sections of the pressure cycle. Alternative segmentations, including whole-cycle and two-window representations, were also evaluated, with the three-window partition providing the strongest overall performance. The three-window partition was therefore used throughout. Each session additionally provides twenty healthy cycles recorded before fault injection; these are windowed identically and reserved for the reference calibration of Section 3.5.

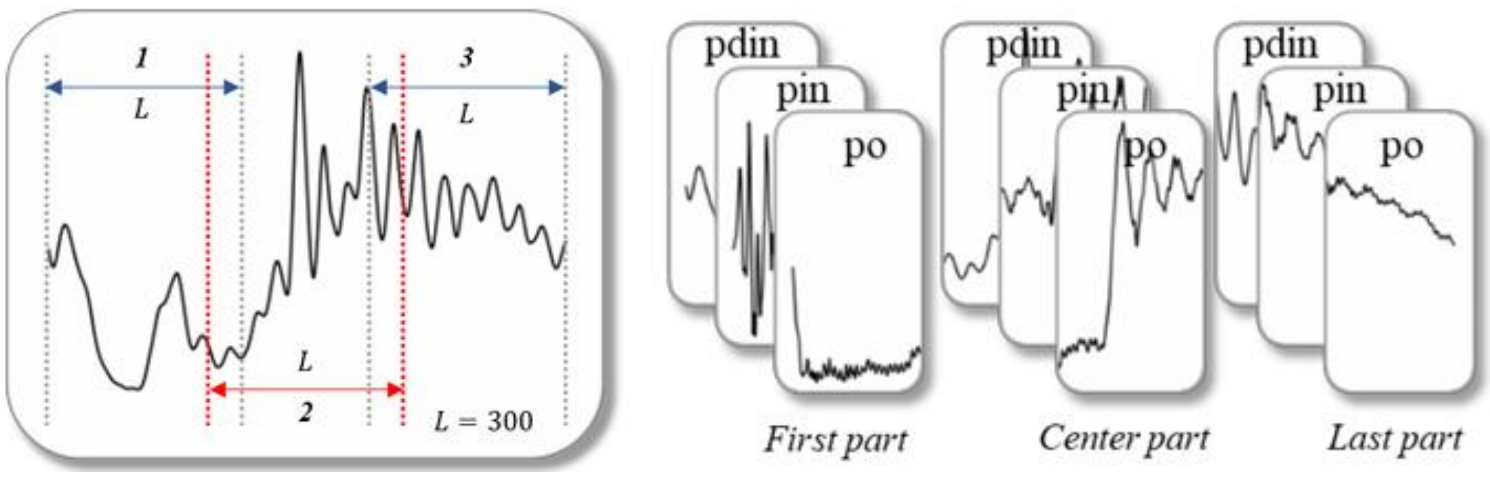

**Fig. 4.** Data preprocessing: Crop-3 with fixed length. Adapted from Kim et al. [3] under CC BY 3.0 US.

## 3.2 Feature Extraction

Each 300-sample window is described by features computed independently on every channel, covering four complementary families: time-domain statistics (shifts in level and amplitude distribution, Section 3.2.1), FFT spectral statistics (broadband energy redistribution, Section 3.2.2), wavelet sub-band statistics (changes confined to particular frequency bands, Section 3.2.3), and Hilbert-envelope statistics (the temporal distribution of energy within the window, Section 3.2.4). A further family of derived features — cross-crop deltas and ratios (Section 3.2.5) encode the within-cycle evolution that the partition of Section 3.1 was designed to expose. In total, each window yields 1,790 candidate features, of which thirty are selected (Section 3.4).

**Table 3.** Summary of the baseline feature groups and their dimensionalities.

| Feature Group | Content | Count |
| --- | --- | --- |
| Crop-wise base statistics | 50 statistics × 9 channel-windows (3 crops × 3 channels) | 450 |
| Cross-crop deltas & ratios | Crop-to-crop differences and ratios of each base statistic | 906 |
| tsfresh Features | Additional per-crop, per-channel statistics, incl. 54 Hilbert-envelope features | 315 |
| Auxiliary Features | Per-crop FFT/WPT summaries, DTW and template-comparison features | 119 |
| Total | | 1,790 |

### 3.2.1 Time-domain statistics

Basic statistics per channel — mean, RMS, energy, extrema, skewness, and kurtosis — together with the classical dimensionless indicators of machinery diagnostics: crest, impulse, clearance, and shape factors [Randall]. Leakage and throttling wear shift the mean and RMS level, while impact-type damage fattens the amplitude distribution, raising kurtosis and the crest and impulse factors.

### 3.2.2 Fast Fourier Transform (FFT)

Per-channel features from the periodogram: the strongest spectral peaks, global shape statistics (centroid, bandwidth, rolloff, flatness, entropy), and the energy ratios of six frequency bands. These capture the redistribution of energy from the low-frequency working band toward higher frequencies that distinguishes a damaged, broadband spectrum from a discrete-line healthy one.

### 3.2.3 Wavelet

A four-level db4 decomposition yields, for each detail sub-band and the final approximation, its energy, standard deviation, and entropy. The sub-band energies act as a compressed time–frequency image: a fault damping one resonance moves energy between adjacent bands without changing the total RMS.

### 3.2.4 Hilbert-Envelope Features

Impact-related faults can alter the amplitude modulation of high-frequency structural responses, even when the corresponding changes are not clearly visible in the raw spectrum. For a signal $x(t)$, the analytic signal is defined as

$$z(t) = x(t) + j\mathcal{H}\{x(t)\},$$

where $\mathcal{H}\{\cdot\}$ denotes the Hilbert transform. The instantaneous envelope is then obtained as

$$a(t) = | z(t) |.$$

Features derived from the envelope include its standard deviation, crest factor, spectral entropy, and the frequency and power of its dominant spectral peak. As illustrated in Fig. 5, the Hilbert-envelope entropy of the center window of the oil-outlet pressure channel exhibits substantial class-dependent variation and clearly separates F4 from F6 in the LOIO folds. These results indicate that envelope-derived features provide complementary information about localized amplitude modulation that is not fully captured by conventional time-domain or FFT features.

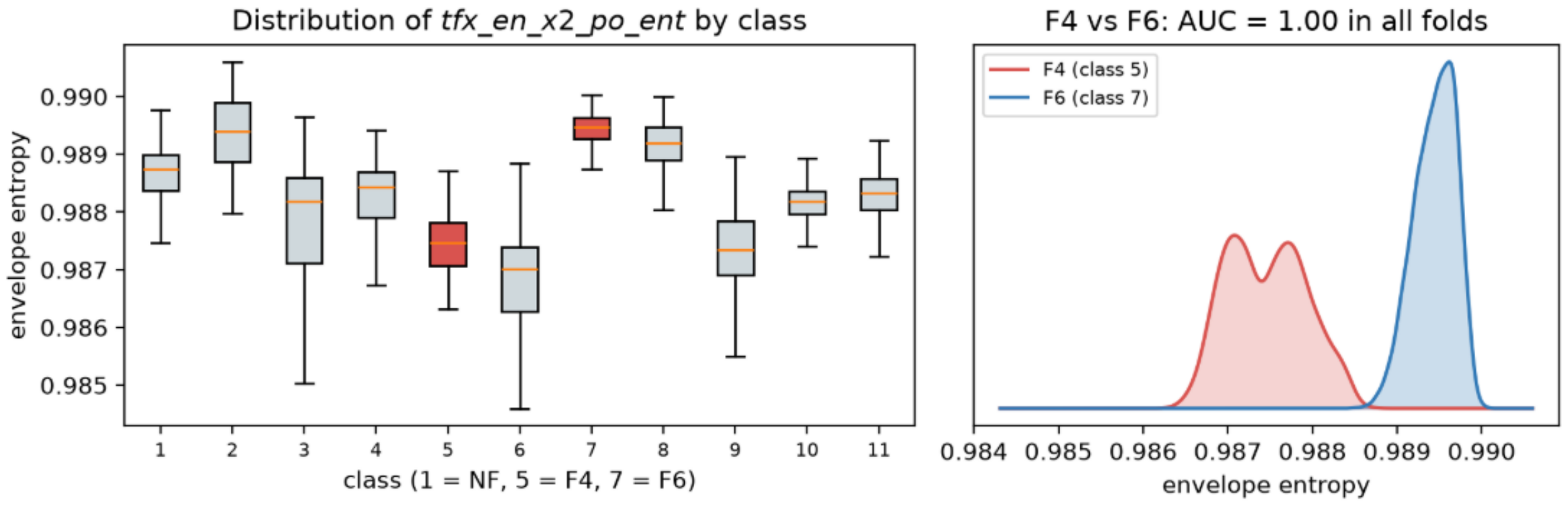

**Fig. 5.** Class-wise distribution of Hilbert-envelope entropy extracted from the center window of the oil-outlet pressure channel ($p_o$). The right panel highlights the separation between F4 (class 5) and F6 (class 7) across the LOIO folds.

### 3.2.5 Cross-crop features

The feature families described above characterize each crop independently and therefore do not explicitly capture how the signal evolves over the course of an impact cycle. For each base statistic, pairwise differences and ratios between crops are appended to represent changes from the beginning to the center and end of the cycle. The difference features capture absolute temporal variation, whereas the ratio features describe relative changes and partially reduce sensitivity to machine-specific signal scales. These cross-crop features therefore complement the crop-wise statistics by encoding the within-cycle evolution of the pressure signals.

## 3.3 Quantile Mapping

Quantile mapping (Qmap) removes monotone distributional distortion between recording sessions. For each fold, the reference is formed from all cycles of the four training machines — no sampling is involved — by sorting each feature column separately, giving one empirical reference distribution per feature. Every value, in both the training and the held-out test data, is then replaced by its percentage of rank within this reference:

$$\tilde{x} = \frac{1}{2n} \sum_{i=1}^{n} \left[ \left( x_i^{train} < x \right) + \left( x_i^{train} \leq x \right) \right]$$

where $x_1^{train}, \ldots, x_n^{train}$ are the training values of the feature in that fold. After the transform, every feature follows a uniform marginal on $[0, 1]$ on a common scale for all machines: any machine-level difference that acts as a monotone transformation of the feature — sensor offset, gain, or a nonlinear transfer-function drift — is removed, while the within-machine ordering that carries the fault information is preserved. The reference is estimated from training data only and no test label is used.

## 3.4 Feature selection

For each cross-validation fold, the CatBoost classifier is trained on the qmapped full pool and the 30 features with the highest built-in importance are retained; the selection is recomputed independently in every fold, using only training-machine labels. Table 4 lists the Top 30 features of the fold-1 selection, ordered by importance score.

**Table 4.** Top 30 features, order by CatBoost importance score.

| Rank | Sensor | Crop | Feature | Type |
| --- | --- | --- | --- | --- |
| 1 | pin | x1 | Mean of the three largest absolute amplitudes | Time |
| 2 | pin | x3 | Shannon entropy of the normalized power spectrum | Frequency |
| 3 | po | x2 | Shannon entropy of the normalized power spectrum | Frequency |
| 4 | pin | x2 | Energy fraction in the 15–25 kHz band | Frequency |
| 5 | pin | x1 | Energy fraction in the 15–25 kHz band | Frequency |
| 6 | pin | x3 | Energy fraction in the 15–25 kHz band | Frequency |
| 7 | pin | x1 | Second coefficient of an AR(4) model | Time |
| 8 | pin | x3 | Ratio of the first to second FFT peak amplitude | Frequency |
| 9 | po | x2 | Frequency below which 85% of the spectral energy lies | Frequency |
| 10 | pin | x2 | Fourth coefficient of an AR(4) model | Time |
| 11 | pin | x1 | Maximum minus minimum | Time |
| 12 | po | x2 | Entropy of the Hilbert envelope amplitude† | Time |
| 13 | pin | x1→x2 | Difference in mean between the two crops | Cross-crop |
| 14 | pdmp | x3 | Second Welch spectral-density coefficient | Frequency |
| 15 | pin | x1 | Longest run of samples below the mean | Time |
| 16 | pdmp | x1 | Power at the third FFT peak | Frequency |
| 17 | pdmp | x1 | Third Welch spectral-density coefficient | Frequency |
| 18 | pdmp | x1 | RMS of the above-mean half of the signal | Time |
| 19 | po | x2 | Median level | Time |
| 20 | po | x2 | RMS of the above-mean half of the signal | Time |
| 21 | pin | x2 | Third Welch spectral-density coefficient | Frequency |
| 22 | pin | x3 | Energy fraction in the 0–1 kHz band | Frequency |
| 23 | po | x1→x2 | Difference in maximum between the two crops | Cross-crop |
| 24 | po | x3 | Second coefficient of an AR(4) model | Time |
| 25 | po | x2 | Longest run of samples above the mean | Time |
| 26 | pin | x3 | Power at the second FFT peak | Frequency |
| 27 | pin | x1→x3 | Ratio of range between the two crops | Cross-crop |
| 28 | pdmp | x1 | Second coefficient of an AR(4) model | Time |
| 29 | pin | x1→x3 | Difference in minimum between the two crops | Cross-crop |
| 30 | pin | x1 | Minimum value | Time |

### **3.5 Health reference-Alignment** (Domain Adaptation)

Each individual provides twenty reference healthy cycles recorded before fault injection; these are used as a machine-specific anchor. After quantile mapping, the residual offset between the test machine and the training pool is estimated for each selected feature $j$ on the healthy data only:

$$\delta_j = median_j\left(X_{test}^{ref}\right) - median_j\left(X_{train}^{ref}\right),\ \hat{X}_j = \tilde{X}_j - \delta_j$$

where $X^{ref}$ denotes the reference cycles and $\tilde{X}_j$ the qmapped feature. The correction is subtracted from the test features only, removing the residual baseline difference between machines that survive quantile mapping. This correction targets the component of the machine signature shared by the test machine’s healthy and faulty cycles and therefore unlikely to provide useful class information.

### **3.6 Pair-specific sub-models** (Domain Adaptation)

Rather than choosing target pairs by inspection, we rank all class pairs with non-zero confusion in the base classifier's cross-validation confusion matrix by their error count α, and retain the pairs with α ≥ α_min, where α_min is set to 10% of the largest count (α_min = 59.1). The rule retains exactly two pairs, F6/F7 (α = 591) and NF/F4 (α = 141); the third-ranked pair carries less than one third of the second's count. Table 5 validates the selection: the two retained pairs improve accuracy substantially when their sub-model is applied, whereas no excluded pair gains more than 0.11 points. Thresholds between 8% and 20% of the largest count select the same two pairs.

**Table 5.** Pair screening based on the Top-30 classifier’s confusion matrix pooled over folds, after health-reference calibration—the operating point at which the sub-models act. Fig. 8 shows the uncalibrated Top-30 baseline, so its confusion counts and full pair ranking differ from those in this table. For each pair with non-zero confusion, the corresponding sub-model described in Section 4.2 is trained, and its change in accuracy is measured.

| Pair | Error Count (α) | Δ acc (%) | Fix / Break per fold | Used |
| --- | --- | --- | --- | --- |
| F6/F7 | 591 | **+1.22** | 106.8 / 16.2 | ✓ |
| NF/F4 | 141 | **+0.36** | 25.4 / 3.0 | ✓ |
| F7/F9 | 45 | +0.11 | 9.0 / 0.2 | ✗ |
| NF/F2 | 36 | +0.09 | 7.2 / 2.6 | ✗ |
| F2/F10 | 35 | +0.09 | 7.0 / 0.2 | ✗ |
| Others (13 pairs) | ≤19 each | ≤+0.03 or negative | – | ✗ |

### 3.6.1 Sub-Model: MMD-regularized logistic regression

Both sub-models share a single formulation. Let $(a, b)$ denote the target pair. A linear score

$$s(x) = w^\top z + b$$

is fitted on the standardized selected features of the training machines' cycles of class $a$ or $b$ (source), with the same two classes of the test machine — unlabeled — as target:

$$\min_{w,b} BCE(s, (X_s)\, y_s) \; + \; \lambda\, MMD^2\big(s, (X_s)\, s(X_t)\big) \; + \; \frac{\mu}{2} \parallel w \parallel^2$$

The first term is the binary cross-entropy of the pair classification; the second penalizes any projection direction on which the two machines' score distributions differ, forcing the boundary to lie along machine-invariant axes; the third is ridge regularization. The MMD is a kernel-based two-sample distance between two distributions [Gretton et al., 2012]: for samples $\{u_i\}$ and $\{v_j\}$ and a Gaussian kernel $k$,

$$MMD^2 = \frac{1}{n^2} \sum_{i,i'} k\,(u_i, u_{i'}) + \frac{1}{m^2} \sum_{j,j'} k\,(v_j, v_{j'}) - \frac{2}{nm} \sum_{i,j} k\,(u_i, v_j)$$

which vanishes if and only if the two samples come from the same distribution. Here it is computed on the projected scores $s(x)$, so it measures the machine mismatch only along the direction the decision uses; a multi-bandwidth RBF kernel with median-heuristic scaling is used.

## 3.7 Evaluation

Performance is evaluated primarily using accuracy under leave-one-individual-out (LOIO) cross-validation. Each of the five training machines (M1, M2, M4, M5, and M6) is held out in turn. The model is trained on labeled fault cycles from the other four machines, while the held-out machine’s fault cycles form the test set. Its twenty unlabeled healthy reference cycles are reserved for the reference calibration described in Section 3.5 and are not used to train the classifier. Unlike a random split, this protocol never places cycles of the same machine in both the training and test sets, which would leak machine-specific signatures. No label or feature statistic of the test machine is used at any stage, except the health-anchor calibration of Section 3.5, which uses only the twenty unlabeled healthy reference cycles provided by the benchmark. All results are reported as mean and standard deviation over five folds.

$$Accuracy = \frac{Correctly\ classified\ cycles}{Total\ number\ of\ cycles}$$

# 4. Experiment

This section evaluates the system described in Section 3 under the LOIO protocol of Section 3.7. Section 4.1 establishes the main result: a gradient-boosted classifier on thirty selected features, without tuning or post-processing. Sections 4.2–4.4 then add the remaining stages — reference calibration, the pair-specific sub-models, and hyper-parameter tuning — and quantify the contribution of each. All numbers are accuracy in percent, averaged over five folds, unless stated otherwise.

## 4.1 Result

Table 6 reports four configurations. **Baseline** trains CatBoost with default hyper-parameters on all 1,790 features in their raw form. **Baseline+Qmap** applies quantile mapping (Section 3.3) to the same 1,790-feature pool. **Top-30** additionally restricts the input to the thirty most important features per fold (Section 3.4); this configuration, with Qmap and reference calibration, is the baseline for all subsequent experiments. **Top-30 (tuned)** repeats Top-30 with Optuna-tuned CatBoost hyper-parameters.

**Table 6.** Main Results. (Accuracy)

| Fold | **Baseline** | **Base+Qmap** | **Top-30** | **Top-30 (tuned)** |
| --- | --- | --- | --- | --- |
| Feature # | 1790 | 1790 | 30 | 30 |
| 1 (M1) | 97.3738 | 97.5653 | 94.2826 | 96.3753 |
| 2 (M2) | 95.8815 | 96.1612 | 96.5679 | 97.8264 |
| 3 (M4) | 98.1835 | 98.3151 | 97.6043 | 98.3415 |
| 4 (M5) | 99.5612 | 99.6365 | 97.3800 | 97.8062 |
| 5 (M6) | 98.3602 | 98.4209 | 98.0869 | 98.5727 |
| Mean | 97.8720 | 98.0198 | **96.7843** | 97.7844 |
| Std | 1.3601 | 1.2770 | 1.5024 | 0.8543 |

## **4.2 Sub-model** (Domain Adaptation)

From Fig. 6, the errors of the Top-30 baseline are far from uniformly distributed: they concentrate on two class boundaries ‘7'/'8' (478 + 274 = 752) and '1'/'5' (140 + 22 = 162) which together account about 80% of total error cases. All other classes are classified with few confusions. This directly motivates one pair-specific sub-model per boundary. Each sub-model targets one confusion boundary and is trained only on the source samples of that class pair: Sub-model 1 on classes '7'/'8' (F6/F7), Sub-model 2 on classes '1'/'5' (NF/F4). At inference, a sub-model replaces the main model's prediction only when that prediction falls inside its pair (two-sided gate), deciding between the two classes by the sign of $s(x)$; the two gates are disjoint, so the sub-models never interact. The MMD term is what makes the two-sided gate safe: it aligns the decision function with the test-machine distribution, and without it ($\lambda = 0$) the same gate would *increase* errors, whereas at $\lambda = 2$ it fixes about 30 and breaks fewer than 3 per fold on the '1'/'5' pair.

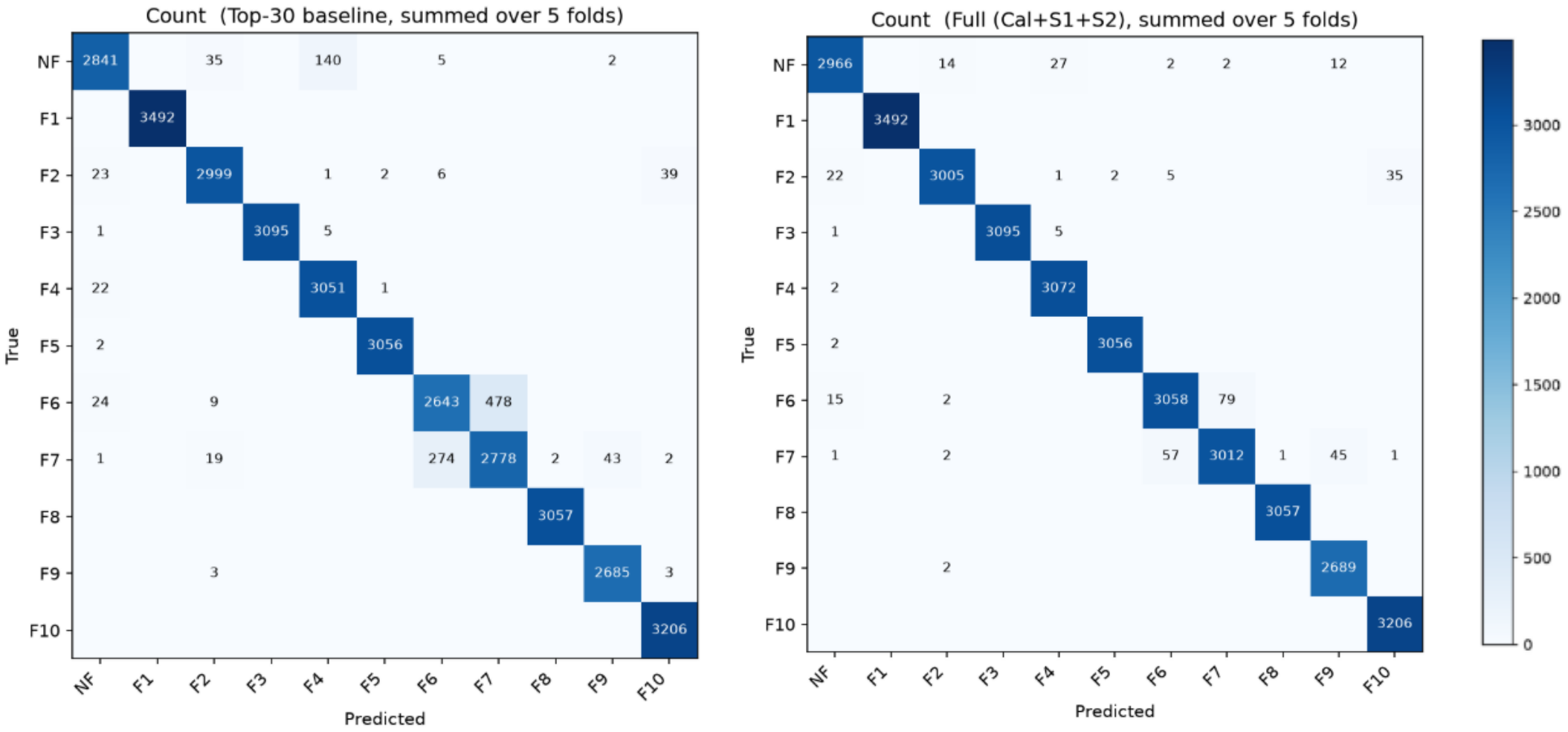

**Fig 6.** Confusion matrices pooled over five folds: (a) the untuned Top-30 baseline classifier and (b) the full untuned system with reference calibration and both pair-specific sub-models.

## **4.3 Result of Sub model and Reference Calibration**

Tables 7 and 8 report the dominant pairwise errors and per-fold accuracy, respectively, for the untuned Top-30 system. Reference calibration alone reduces errors from 914 to 732 (96.78% → 97.44%); its gain comes mostly from M1, the most shifted machine (94.28% → 97.32%). The sub-models are stronger on their own: Sub-model 1 fixes 594 of the 752 '7'/'8' errors (+1.62 %) and Sub-model 2 fixes 135 of the 162 '1'/'5' errors (+0.42 %). Because the two sub-models act on different class pairs, their gains simply add up, and together they reduce errors to 185 (98.82%). Adding calibration on top gives the full system, which reaches **99.02% ± 0.76%** with 165 errors across the four selected misclassification directions — an 82% reduction over the Top-30 baseline.

**Table 7.** Top 30 (Untuned) adding Ref calibration with 2 sub models.

| True Label | Pred Label | Top-30 | +Ref Cali | Add Sub-model 1 | Add Sub-model 2 | Add Sub-model 1,2 | Full (+Ref+S1+S2) |
|---|---|---|---|---|---|---|---|
| '7' | '8' | 478 | 290 | 85 | 478 | 85 | 79 |
| '8' | '7' | 274 | 301 | 73 | 274 | 73 | 57 |
| '1' | '5' | 140 | 119 | 140 | 25 | 25 | 27 |
| '5' | '1' | 22 | 22 | 22 | 2 | 2 | 2 |
| Total Error | | 914 | 732 | 320 | 779 | 185 | 165 |
| Reduce (%) | | - | 19.9% | 65.0% | 14.8% | 79.8% | 82.0% |

**Table 8.** Top 30 (Untuned) adding Ref calibration with 2 sub model Per-fold accuracy (%).

| Fold | Top-30 | +Ref Cali | +S1 | +S2 | +S1,2 | Full (+Cal+S1+S2) |
|---|---|---|---|---|---|---|
| 1 (M1) | 94.2826 | 97.3191 | 96.4847 | 95.9513 | 98.1535 | 99.0289 |
| 2 (M2) | 96.5679 | 96.5679 | 99.3517 | 96.5679 | 99.3517 | 99.3771 |
| 3 (M4) | 97.6043 | 97.7623 | 97.5648 | 97.6043 | 97.5648 | 97.7491 |
| 4 (M5) | 97.3800 | 97.4050 | 99.8120 | 97.3549 | 99.7869 | 99.7618 |
| 5 (M6) | 98.0869 | 98.1476 | 98.7853 | 98.5424 | 99.2408 | 99.1801 |
| Mean | 96.7843 | 97.4404 | 98.3997 | 97.2042 | 98.8195 | 99.0194 |
| Std | 1.5024 | 0.5876 | 1.3614 | 0.9935 | 0.9239 | 0.7614 |

## 4.4 Hyper-parameter Tuning

Finally, we tune the CatBoost hyper-parameters of the main Top-30 model with **Optuna** (550 iterations, depth 5), using the same five-fold LOIO accuracy as the objective. Since tuning maximizes the same metric that we report, the tuned numbers are mildly optimistic; the comparison of interest is the consistency gain. Table 9 shows the effect on both the Top-30 baseline and the full system. Tuning improves the Top-30 baseline from 96.78% to 97.78% and cuts its fold-to-fold spread nearly in half (std 1.50 → 0.85), showing that default parameters underfit the shifted machines rather than the average case. On the full system, tuning adds a further +0.15 % (99.02% → 99.17%) and reduces the std from 0.76 to 0.58, so the sub-models and calibration carry most of the gain and tuning mainly stabilizes the result. The best overall configuration reaches 99.17% ± 0.58%.

**Table 9.** Top 30 with Sub model and Reference Calibration, before and after Optuna.

| Method | Tuning | Mean | Std | Total Error | Reduce (%) |
|---|---|---|---|---|---|
| Top-30 | ✗ | 96.7843 | 1.5024 | 914 | - |
| Top-30 | ✓ | 97.7844 | 0.8543 | 611 | 33.1% |
| Full (Cal+S1+S2) | ✗ | 99.0194 | 0.7614 | 165 | 82.0% |
| Full (Cal+S1+S2) | ✓ | **99.1747** | **0.5803** | 161 | 82.4% |

# 5. Discussion & Limitations & Future Works

## 5.1 Discussion

- CatBoost with suitable top thirty features, already reaches 96.78%; since 80% of its errors sit on two class boundaries (Fig. 8), we corrected those boundaries directly instead of strengthening the classifier.
- Reference calibration exploits the healthy reference cycles shipped with each machine: subtracting the held-out machine's median feature shift adds +0.20% on top of the specialists and +0.66% on its own, with the largest gain (+3.04%) on the most shifted machine.
- Targeted corrections dominated tuning: the two MMD-regularized pair specialists contributed +2.04%, an order of magnitude more than hyper-parameter tuning (+0.15% on the full system). The MMD term was essential, not cosmetic: with $\lambda = 0$ the same two-sided gate loses about 0.8%; at $\lambda = 2$ it fixes far more errors than it breaks.

## 5.2 Limitations

- No labeled validation or test set is available, so all model selection relies on cross-validation over the five training individuals; with five folds, the reported standard deviation is uncertain.
- The sub-models are fixed to the two pairs observed in this study; a deployment machine whose dominant confusion lies elsewhere would require re-screening and retraining the specialists.
- Hyper-parameter tuning was performed on the same LOIO objective we report, so the tuned result (99.17%) is mildly optimistic; the untuned system (99.02%) is the more conservative estimate.

## 5.2 Future Works

- Evaluate the official blind validation and test individuals using the challenge scoring, to measure the true generalization gap directly.
- Replace hand-crafted features with a learned representation trained jointly with the MMD objective (e.g., an x-vector-style TDNN); interpretability is not critical in this application, and MMD has already proven effective at the decision level.
- Add more sub-models if needed: our screening step already scores every pair of classes by how often they are confused, so if a future machine shows a new dominant confusion, a third sub-model can be added the same way (the $3^{rd}$ pair would add +0.11%).

# 6. Conclusion

This report proposed a fault diagnosis system for the 2022 PHM Conference Data Challenge, evaluated under a leave-one-individual-out protocol over the five training machines since the official validation and test sets are unlabeled. We first generated 1,790 time-series features and selected the thirty most informative ones per fold, with quantile mapping applied to reduce the per-machine distribution shift.

A CatBoost classifier on these features reaches 96.78% ± 1.50%. We then added reference calibration and two MMD-regularized pair specialists to resolve the dominant F6/F7 and NF/F4 confusions. These stages raise the accuracy to **99.02% ± 0.76%** without any tuning and reduce the dominant pair errors by 82%. With Optuna-tuned base hyper-parameters, the system reaches **99.17% ± 0.58%** and reduces the total number of errors by **82.4%** relative to the untuned Top-30 baseline.

The results demonstrate that a carefully engineered feature-based pipeline, combined with lightweight distribution adaptation and targeted specialist classifiers, can achieve highly accurate and computationally efficient cross-machine fault diagnosis. The proposed system also maintains low computational overhead and strong interpretability, making it suitable for practical industrial PHM applications.

**Acknowledgment:** The author would like to thank Connie Y. S. Jiang for her valuable feedback and support during the development of this work, and Hanqi Su for his assistance with the arXiv endorsement process.

# 7. Appendix: Additional Ablation Studies

## 7.1 Effect of Cycle Segmentation: Whole vs Crop-2 vs Crop-3

**Table 10.** Accuracy and macro-F1 score of CatBoost using whole-cycle, two-window, and three-window representations under LOIO cross-validation.

| Feature | # | Whole | | Crop2 | | Crop3 | |
| --- | --- | --- | --- | --- | --- | --- | --- |
| Base | 42 | 0.661007 | 0.616936 | 0.680588 | 0.641113 | 0.694135 | 0.642982 |
| Base+FFT | 96 | 0.881116 | 0.872078 | 0.867706 | 0.856647 | 0.934804 | 0.930444 |
| Base+FFT+wavelet | 150 | 0.896461 | 0.889159 | 0.872545 | 0.856877 | 0.944743 | 0.941148 |
| DTW Ref by health | 180 | 0.710742 | 0.688523 | 0.880762 | 0.869996 | 0.885977 | 0.879084 |
| Base+FFT+wavelet+health | 330 | 0.909448 | 0.903294 | 0.893179 | 0.880833 | 0.938423 | 0.935514 |
| DTW Ref by fault label | 198 | 0.598330 | 0.579430 | 0.653511 | 0.625719 | 0.726890 | 0.749769 |
| Base+DTW | 240 | 0.324585 | 0.276395 | 0.875224 | 0.863015 | 0.936335 | 0.933178 |
| cross sensor | 9 | 0.677246 | 0.640161 | 0.457516 | 0.408328 | 0.508309 | 0.467058 |
| Base+cross sensor | 51 | 0.719065 | 0.689047 | - | - | - | - |
| Base+FFT+wavelet+health+DTW | 528 | 0.911555 | 0.905729 | 0.893158 | 0.881146 | 0.959589 | 0.958604 |
| Base+FFT+wavelet+health+DTW+cross sensor | 537 | 0.919230 | 0.914048 | 0.894476 | 0.881975 | 0.953016 | 0.950783 |

## 7.2 Feature Representation Ablation

**Table 11.** Comparison of candidate feature representations across three gradient-boosting classifiers.

| ID | Feature Set | Added Features | # | CatBoost | XGBoost | LightGBM |
| --- | --- | --- | --- | --- | --- | --- |
| A | Literature-Based Feature Set | 16 features from paper Table 2 | 72 | - | - | - |
| B | Crop-3 Handcrafted Baseline | Crop3 base + (Time, FFT, Band Energy, WPT, etc.) | 1349 | - | - | - |
| C | Extended Handcrafted Baseline | Baseline | 1420 | 0.9651 | 0.9570 | 0.9387 |
| D | Baseline + Fold-Safe DTW | +44 DTW features | 1464 | 0.9654 | 0.9565 | 0.9408 |
| E | Baseline + Non-Fold-Safe DTW | +594 DTW features | 2014 | 0.9600 | 0.9540 | 0.9294 |
| F | Baseline + DTW + Entropy and Cross-Correlation | +162 features | 1637 | 0.9633 | 0.9528 | 0.9186 |
| U | **Proposed Candidate Feature Pool** | +315 features | 1790 | 0.9782 | 0.9592 | 0.9445 |
| V | Baseline + DTW + ROCKET | +4000 kernels | 5475 | 0.9745 | 0.9433 | 0.9483 |
| Vq | Baseline + DTW + ROCKET + Quantile Mapping | QMAP enhancement | 5475 | 0.9745 | 0.9433 | 0.9473 |
| W | Baseline + DTW + X-Vector PCA | +64 PCs | 1539 | 0.9635 | 0.9596 | 0.9347 |
| X | Candidate Pool + Additional Trend and Spectral Features | Trend / FFT / Entropy | 1925 | 0.9758 | 0.9589 | 0.9413 |
| Y | Candidate Pool + ROCKET Ensemble | Ensemble version | 5790 | 0.9789 | 0.9432 | 0.9509 |
| J | Compact Top-60 Representation + Context Features | Compact model | 180 | 0.9611 | 0.9522 | 0.9389 |